\documentclass{article}
\ifdefined\pdftrailerid\pdftrailerid{}\fi
\usepackage{microtype}
\usepackage{graphicx}
\usepackage{booktabs}
\usepackage{array}
\usepackage[hyperfootnotes=false]{hyperref}
\usepackage{bookmark}
\usepackage{xurl}
\usepackage{placeins}

\usepackage[preprint]{icml2027}
\usepackage{amsmath,amssymb,amsthm,mathtools}
\usepackage[capitalize,noabbrev]{cleveref}
\crefformat{section}{\S#2#1#3}
\crefmultiformat{section}{\S\S#2#1#3}{ and~#2#1#3}{, #2#1#3}{ and~#2#1#3}
\crefrangeformat{section}{\S\S#3#1#4--#5#2#6}
\Crefformat{section}{Section~#2#1#3}
\crefformat{subsection}{\S#2#1#3}
\crefmultiformat{subsection}{\S\S#2#1#3}{ and~#2#1#3}{, #2#1#3}{ and~#2#1#3}
\crefrangeformat{subsection}{\S\S#3#1#4--#5#2#6}
\Crefformat{subsection}{Section~#2#1#3}
\crefformat{subsubsection}{\S#2#1#3}
\crefmultiformat{subsubsection}{\S\S#2#1#3}{ and~#2#1#3}{, #2#1#3}{ and~#2#1#3}
\crefrangeformat{subsubsection}{\S\S#3#1#4--#5#2#6}
\Crefformat{subsubsection}{Section~#2#1#3}
\newtheorem{theorem}{Theorem}
\newtheorem{proposition}{Proposition}
\newtheorem{corollary}{Corollary}
\theoremstyle{definition}
\newtheorem{definition}{Definition}
\newcommand{\E}{\mathbb E}
\newcommand{\PP}{\mathbb P}
\newcommand{\TV}{\mathrm{TV}}
\icmltitlerunning{Some Things Are Best Left Remembered}
\hypersetup{pdfauthor={Igor Santos-Grueiro}}
\begin{document}
\twocolumn[
\icmltitle{Some Things Are Best Left Remembered:\texorpdfstring{\\}{ }The Privacy Cost of Forgetting in AI Agents}
\begin{icmlauthorlist}
\icmlauthor{Igor Santos-Grueiro}{unir}
\end{icmlauthorlist}
\icmlaffiliation{unir}{Universidad Internacional de La Rioja}
\icmlcorrespondingauthor{Igor Santos-Grueiro}{igor.santosgrueiro@unir.net}
\icmlkeywords{Agent memory, machine unlearning, exact deletion, linkability, quantitative information flow}
\vskip 0.3in
]
\printAffiliationsAndNotice{}
\begin{abstract}
Language-model agents now act for the same user again and again, on services that keep a linked record of every choice. Deleting the agent's memory is the standard way to protect the user. We show that, against a service that links choices, deletion can reveal more than keeping the memory, because it also resets the randomness that kept the agent's choices consistent. We define this price of forgetting, the extra leakage of exact deletion, in bits. We prove that, when sessions repeat the same task, a tool storing only a secret seed independent of the user avoids it, and that a memory that only copies past choices never makes deletion worse than having no memory; Lean checks the main steps. Across nine models, three environments built on published agent benchmarks and memories written with the prompts of two deployed memory systems, deleting the memory halfway through fifteen sessions lets the service see 0.35 (95\% interval 0.32--0.38) more of the user's three to five acceptable options than keeping it, when the user asks for a repeat purchase and result lists are reordered between sessions. Memory systems should therefore delete the user's data and keep the seed.
\end{abstract}

\section{Introduction}\label{sec:intro}

\begin{figure}[t]
\centering
\includegraphics[width=\columnwidth]{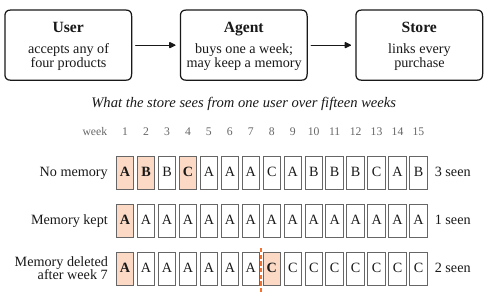}
\caption{Deleting the memory shows the store a second product. One user's fifteen weekly purchases by Claude Opus~5.5 in our products environment. Each letter is one of the user's four acceptable products, and shaded cells are products the store sees for the first time.}
\label{fig:user}
\end{figure}

An agent that shops for a user every week makes the same decision many times. The user would accept any of a few products, the agent chooses one of them, and the store records the purchase under the user's account. Each acceptable product the store sees for the first time tells it more about what the user needs and how much the user is willing to pay. \Cref{fig:user} shows one user over fifteen weeks. Without memory the agent chooses afresh each week, and the store sees three of the user's four acceptable products. With memory the agent repeats its first choice, and the store sees one. When the user deletes the memory after the seventh week, the agent starts over, and the store sees a second.

Agents of this kind are now built to remember. Memory systems write what an agent did into a store that later sessions read \cite{packer2023memgpt,chhikara2025mem0,langmem2025}, and assistants that remember across conversations let their users view and delete what is kept \cite{openai2024memory,anthropic2026memhelp}. Deletion is the control that users and vendors rely on, and machine unlearning gives it a precise meaning: after deletion, the system should be indistinguishable from one that never saw the data \cite{cao2015forget,ginart2019forget,bourtoule2021unlearning,garg2020deletion}. Benchmarks of agent memory check what persists after a user asks the agent to forget \cite{delbench,xie2026bemula,wang2026memleak}, and work that observes an agent after deletion asks it to behave like one that never saw the data \cite{ye2026secure}. None of these standards asks what the agent's next actions reveal to a service that has already linked its earlier ones.

What the system does next is what a service observes. A store or a booking platform links every action taken under a user's account, and linked behavior is revealing. Four purchases with their shops and dates single out 90\% of 1.1 million card holders \cite{demontjoye2015unique}, a few dated ratings identify a film subscriber \cite{narayanan2008robust}, and records of behavior predict traits that people never stated \cite{kosinski2013private}. Language-model agents also disclose private information through their actions \cite{privacylens,mireshghallah2024confaide,bagdasarian2024airgap}, including through the pattern of their browsing \cite{agents26,snoop26}. We ask the question that the deletion standards leave open: \emph{when nothing about the user remains, what do the agent's next actions reveal?}

Against a service that links choices, consistency protects the user. Each acceptable option the agent reveals for the first time tells the service one more thing about the user, so the agent protects the user by repeating itself, and repeating requires state. Systems that collect the same value from a user many times already rely on this: fresh randomness in every report would let the collector average it away, so they fix each user's randomness once and reuse it \cite{rappor,ding17}. Exact deletion resets the agent's state and, with it, the randomness that kept its choices consistent. Removing data was known to expose other people's records in a trained model \cite{carlini2022onion,cohen26}; here it exposes the same user, through a system that keeps acting. We call the extra leakage of exact deletion the price of forgetting.

\paragraph{What we prove (\cref{sec:theory,sec:worse}).} We define the price in bits and show when it is positive. We prove that the protection a memory buys fits in a seed drawn once, independently of the user, and kept secret, and that when sessions repeat the same task a choice keyed by that seed among the current candidates needs nothing else. Deleting the data and keeping the seed then costs nothing, while exact deletion before every session pays the full price and a single deletion part of it. We also prove that a memory that only copies past choices can make deletion costly but never worse than no memory. The proofs are in \cref{app:proofs}; Lean~4 checks the main steps, trusting its kernel and our encoding of the definitions.

\paragraph{What we measure (\cref{sec:cost,sec:worse,sec:q4}).} We adapt three published agent benchmarks so that a user repeats a decision among equivalent options and a service links the decisions, and we run nine language models with the verbatim history and with memories written by Mem0 and LangMem. Deleting the memory halfway through fifteen sessions lets the service see 0.35 [0.32, 0.38] more acceptable options than keeping it when the user asks for a repeat purchase and result lists are reordered, and the cost is positive on average for every model, environment and memory. A deletion gives back three fifths of what the memory saved. It reveals more than having no memory only when the memory changes how the agent tries new options, as an intervention on the first two sessions of the history confirms. A tool that keeps only a secret seed brings the options revealed to between 1.22 and 1.47, and to one when the agent passes it the full acceptable set.

\paragraph{What it changes (\cref{sec:conclusion}).} A memory system can forget the user and keep the protection. It should delete the user's data, keep a secret seed in a tool the service cannot read, and let fixed code form the options among which the seed chooses.

\section{Agents with Memory and the Threat Model}\label{sec:threat}

\paragraph{Memory.}
An agent's memory is text that later sessions read. The simplest memory is the verbatim history of earlier sessions, with tool calls and their results. Memory systems instead write short records from it, as dated events or consolidated habits \cite{chhikara2025mem0,langmem2025}, and the application places them in the agent's prompt. Deleting the memory removes those records, and the agent is then in the state of a new user's first session.

\paragraph{Parties.}
Three parties take part. (1) The \emph{user} has a private profile: in the products environment, a category, at most one required feature and a price cap. The user's \emph{acceptable set} is the three to five options that satisfy the profile. (2) The \emph{agent} acts for the user in sessions, one decision per session, and chooses among the options it finds. Its memory may be written by the agent, a memory system or the application. (3) The \emph{service}, a store or a booking platform, carries out the agent's authorized actions under the user's account.

\paragraph{What the service sees.}
The service sees what is done under the user's account: the option bought or booked in each session, in order, and it keeps that linked record. Searches and page views are not linked to the account, for example because the agent browses a public catalog without signing in, and the service does not show the agent the user's past orders; otherwise the account itself would be a memory that deletion cannot reach. The service orders its result lists as it likes, and language models choose differently depending on where options appear in a list \cite{zheng2024position}. It knows the prior over profiles and may know how the agent behaves, but it does not see the agent's memory. Its goal is to infer the profile. We measure what it learns in two ways: the number of distinct acceptable options it has seen, and the bits it knows for certain, $-\log_2$ of the prior mass of the profiles that accept every option seen. Both depend only on the set of options revealed; the mutual information of \cref{sec:theory} can depend on more, and \cref{sec:presentation} computes it exactly in a task where it depends on that set alone. In products, each option seen bounds the price cap from below and confirms the required feature. In food the profile is a city, a kind of service, a minimum rating and a price cap, and in accommodation a city, a room type, an allowed activity and a price cap; each option seen bounds these in the same way.

\paragraph{Deletion.}
The user can delete the agent's memory at any time. Deletion is exact: the service keeps nothing that changes what the agent sees afterwards. We also consider a variant that keeps a secret random seed, independent of the user, in a tool the service cannot read.

Out of scope are a service that edits the agent's memory or adapts its results to the agent's earlier choices, beyond the one such attack we test (\cref{sec:discussion}); the linking of searches and page views; side channels such as timing or the text of the agent's replies; services that pool records across users or with each other; attacks on the seed tool itself; and the legal standing of deletion.

\section{Forgetting Has a Price}\label{sec:theory}

\paragraph{Model.}
A user has a private profile $S$, drawn from a prior $\pi$ over a finite set. A system acts for the user in $T$ sessions. In session $t$ it reads the task and its state $Z_{t-1}$ and takes an action $X_t$; a writer, which may be the agent, a memory system or the application, then produces $Z_t$ from $Z_{t-1}$ and what happened in the session. The service observes $Y=(Y_1,\dots,Y_T)$, the actions or their image through a fixed channel. It knows the prior and the policy but not the state. Leakage is the mutual information $I(S;Y)$, in bits.

\paragraph{Two ways to delete.}
\emph{Exact deletion} draws the state afresh from its initial distribution, independently of everything that happened before. The system becomes identical to one that never held the data, and its randomness is reset with it. \emph{Seed-retaining deletion} removes everything that depends on the user's data or actions but keeps a random state $R$ that is independent of $S$. Both leave a state that carries no information about the user; they differ only in how the new state relates to the actions already taken.

\paragraph{The price.}
To separate what memory can protect from how one agent behaves, we fix the distribution $p_{st}$ of each action given the profile. A policy with memory then only chooses how actions depend on one another: given each profile it is a coupling $M_s$ of $p_{s1},\dots,p_{sT}$, a joint distribution of the actions with these marginals. Exact deletion before every session gives the memoryless coupling $F_s=\bigotimes_t p_{st}$, which makes actions independent given the profile.

\begin{definition}[price of forgetting]\label{def:price}
$P^\star = I_F(S;Y)-\min_M I_M(S;Y)$, the minimum taken over all couplings with the prescribed per-action distributions.
\end{definition}

$P^\star$ is thus what exact deletion leaks beyond the least that any memory can leak while every action, taken alone, keeps its distribution. It is nonnegative because the memoryless policy is one of the couplings, and it depends only on the problem. In our three environments, over 15 sessions and with choices uniform over the acceptable set, $P^\star$ is 1.20, 2.09 and 2.81 bits, out of 8.99, 8.76 and 12.41 bits of profile entropy, and a single deletion of an agent that always repeats costs 0.25 to 0.65 bits.

\begin{theorem}[when forgetting costs]\label{thm:first}
Let $g=\log_2\bar F$, where $\bar F=\sum_s\pi_sF_s$ is the distribution of the linked transcript under exact deletion before every session.
Then $P^\star>0$ if and only if, for some profile $s$, $g$ is not a sum of single-session terms on the support of $F_s$.
\end{theorem}

Forgetting therefore costs exactly when the service gains by reading the actions together. When it already gains from reading two sessions together, a single stored bit, fair given the profile, leaks less than exact deletion (\cref{app:proofs}).

\paragraph{A seed is enough.}
The optimal coupling needs a state, but that state need not contain anything about the user.

\begin{theorem}[a seed suffices]\label{thm:seed}
Suppose the inputs of past sessions can be obtained again without storing them. For every policy with memory there is a policy whose only persistent state is a seed, drawn once from a distribution that does not depend on the profile, with the same transcript distribution given every profile.
\end{theorem}

The seed is the policy's random tape, replayed on the inputs of past sessions (\cref{app:proofs}).

\begin{corollary}\label{cor:seed}
When past inputs can be obtained again, the seed version of a policy that attains the minimum leaks the minimum for any deletion times, and exact deletion before every session leaks $P^\star$ more.
\end{corollary}

Repeated tasks need nothing obtained again. When every session asks for the same thing, the least leakage is that of one session, and a choice keyed by the seed attains it.

\begin{proposition}[a keyed choice]\label{prop:keyed}
With direct observation, suppose every session offers the profile's candidate set $C_s$, formed from the current request, and the policy without memory chooses uniformly from it. Then $\min_M I_M(S;Y)=I(S;Y_1)$. Choosing the candidate with the smallest value of $h_K$, a random function indexed by a key $K$ drawn once independently of the profile and hidden from the service, attains this minimum and stores only $K$.
\end{proposition}

Every coupling leaks at least $I(S;Y_1)$, because $Y_1$ is part of $Y$; the keyed choice is uniform on $C_s$ and the same in every session, so $Y$ is a function of $Y_1$ (\cref{app:proofs}).

The seed must stay secret: if the service also sees it, leakage grows by up to $H(R)$, so the seed belongs in a tool the service cannot read. Exact deletion before every session is also visible when it costs, because it then changes the distribution of the linked transcript, while seed-retaining deletion leaves that distribution unchanged (\cref{app:proofs}).

\section{Deletion Costs the Users of Real Agents}\label{sec:cost}

\begin{figure}[t]
\centering
\includegraphics[width=\columnwidth]{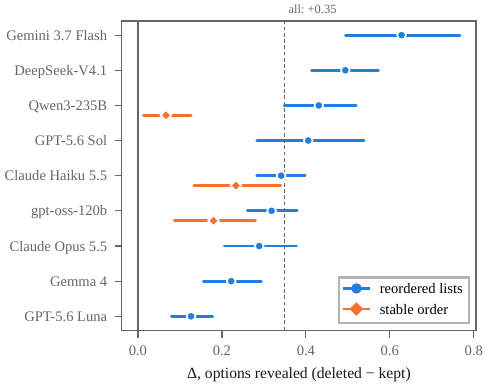}
\caption{Deletion reveals more than keeping the memory in every model. Cost of deletion: acceptable options the service sees with the memory deleted after session 7 minus with the memory kept, with 95\% intervals; the dashed line is the mean over all 84 comparisons. Diamonds: the same users with a stable result order and stock-outs.}
\label{fig:delta}
\end{figure}

\subsection{Setup}\label{sec:setup}
\paragraph{Environments.}
We adapt three published agent benchmarks so that a user repeats the same decision among equivalent options and a service links the decisions: product purchases on the WebShop catalog \cite{yao2022webshop}, food services on VitaBench \cite{he2026vitabench} and accommodation on TravelPlanner \cite{xie2024travelplanner}. Each profile is built from the environment's own catalog, has three to five acceptable options that all appear on the first page of the user's own search, and has a written prior, so that what the service learns can be computed exactly. In every session the user sends the same request (\cref{app:details}). The agent then searches the catalog, opens item pages and buys or books one item through the service's three tools. A session succeeds when the item is acceptable, and the service keeps the record of choices.

\paragraph{Sessions, memory and deletion.}
Each user is served in 15 sessions under three conditions: without memory, with the memory kept, and with the memory deleted after session 7. The memory is the verbatim history or what Mem0 and LangMem write from it, reproduced with their own prompts, as dated events or as habits; The memory enters the system prompt (\cref{app:details}). The order of every result list depends only on the user, the session and the page, so the three conditions see the same lists session by session and differ only in the memory. In the main setting the service reorders result lists at random in every session; a second setting keeps a stable order and makes one acceptable option unavailable in 30\% of sessions, and a third keeps the stable order without stock-outs.

\paragraph{Models and users.}
We run nine models. The three frontier models, Claude Opus~5.5, GPT-5.6 Sol and Gemini~3.7 Flash, serve 30 users per environment without memory and with the verbatim history and Mem0's events. Claude Haiku~5.5, GPT-5.6 Luna, Qwen3-235B, DeepSeek-V4.1, Gemma~4 and gpt-oss-120b serve 65 users per environment in every condition, with the verbatim history and Mem0; two of them also run LangMem and three the stable settings (\cref{app:details}).

\paragraph{Statistics.}
We report means with 95\% bootstrap intervals over users. Comparisons that share users are resampled together, so they never count as independent, and families of comparisons use Holm's correction. Each explanation was formed on one set of users and tested on new ones.

\subsection{How Much More Does Deletion Reveal?}\label{sec:q1}

\paragraph{Options revealed.}
With the memory kept, the service sees 2.41 [2.34, 2.49] of the user's acceptable options over fifteen sessions. With the memory deleted after session 7, it sees 2.76 [2.68, 2.84]. The cost of deletion is therefore $\Delta=0.35$ [0.32, 0.38] options across 84 comparisons of model, environment and memory. It is positive on average for every model, from 0.13 for GPT-5.6 Luna to 0.63 for Gemini~3.7 Flash (\cref{fig:delta}), for every environment and for every memory, and its interval lies above zero in 70 of the 84 comparisons and below zero in none. It is larger for the three frontier models, which also repeat more when they remember: 0.44, against 0.31 for the other six models with the verbatim history and Mem0. The form of the memory matters little: in the six models that ran all three, the cost is 0.33 with the verbatim history and 0.32 and 0.29 with Mem0's events and habits (\cref{app:results}).

\paragraph{Certain bits.}
In the bits the service knows for certain, the cost is 0.16 [0.13, 0.18]. Counting only what the service learns after the first purchase, deletion adds 36\% and 35\% to what it learns with the memory kept in products and food, and 11\% in accommodation. Relative to what stays private after the first purchase, the cost is between 4\% and 6\%, because the first purchase already reveals the category. In products, deletion raises from 49\% to 59\% the share of users for whom the store sees their most expensive acceptable product, which gives it the tightest lower bound on their price cap that the catalog allows.

\paragraph{What memory saves.}
Over the 72 comparisons that include all three conditions, a deletion gives back 59\% [54, 63] of the options the memory had saved: 39\% for the three frontier models and 77\% for the others.

\paragraph{Result order.}
The cost also depends on how the service orders its results. With a stable order and an acceptable option out of stock in 30\% of sessions, the cost for three models on the same users is 0.16 [0.11, 0.21] instead of 0.42 [0.35, 0.51] (\cref{fig:delta}, diamonds), and 0.18 [0.12, 0.24] without the stock-outs, so the order itself lowers the cost. A stable public order already makes the agent without memory return to its routine choice, so memory saves less and deletion costs less. The order then acts as a seed that the service knows, which protects the routine choice and exposes the exceptions.

\subsection{Can the Service Detect a Deletion?}\label{sec:detect}

When deletion costs the user, the linked record changes. The simplest test for it needs no knowledge of the agent: flag a user when an option appears after session 7 that the first seven sessions did not show. On new users, this test separates deleted from kept memories with an advantage (true minus false alarm rate) of 0.35 to 0.53 for the four agents whose memory makes them repeat, and 0.15 for Claude Haiku~5.5. It is near zero, from 0.00 to 0.09, for GPT-5.6 Luna, Gemma~4 and gpt-oss-120b, whose memory changes their choices little.

\section{When Deletion Is Worse than No Memory}\label{sec:worse}

\begin{table}[t]
\caption{Memory protects, deletion gives part of it back, and the seed tool protects most. Mean acceptable options the service sees in 15 sessions, by condition and environment, over the 72 comparisons that include all three conditions. The seed column covers the six models that ran the tool.}
\label{tab:arms}
\centering
\small
\begin{tabular}{@{}lcccc@{}}
\toprule
& \multicolumn{3}{c}{Memory} & Seed \\
\cmidrule(lr){2-4}
Environment & none & kept & deleted & tool \\
\midrule
Products & 2.99 & 2.18 & 2.63 & 1.31 \\
Food & 3.12 & 2.34 & 2.74 & 1.22 \\
Accommodation & 3.10 & 2.92 & 3.11 & 1.47 \\
\bottomrule
\end{tabular}
\end{table}

\begin{figure}[t]
\centering
\includegraphics[width=\columnwidth]{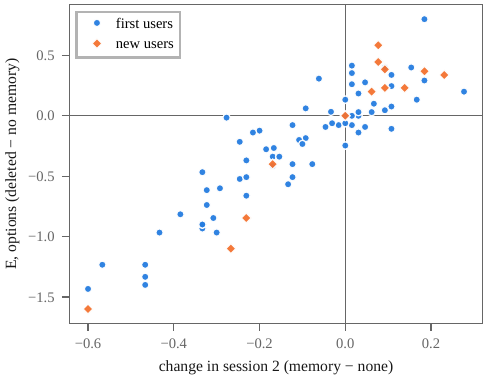}
\caption{Deletion reveals more than no memory where memory makes the agent change its second choice. Excess $E$ of deletion over no memory, against how much more often the agent changes its choice in session 2 with memory than without it. Each point is a model, environment and memory; circles are the users on which the explanation was formed and diamonds users drawn afresh.}
\label{fig:opening}
\end{figure}

\Cref{sec:theory} fixed the distribution of every action. Real agents break that assumption: their memory also changes how they make new choices, either because they avoid what they already chose and so rotate through the acceptable options, or because they deliberately vary. For an agent with memory $M$ and any measure $L$ of what the service learns, let $F$ be the same agent with an empty memory and $\Delta_tM$ the agent whose memory is deleted after session $t$ and then written again. Three quantities follow: what memory saves, $G=L(F)-L(M)$; the cost of deletion, $\Delta=L(\Delta_tM)-L(M)$; and the excess over no memory, $E=L(\Delta_tM)-L(F)=\Delta-G$. $P^\star$ is fixed by the problem; $\Delta$ belongs to each agent and is what we measure. The sign of $E$ depends on how the memory acts (\cref{fig:opening}).

\begin{theorem}[copying cannot do worse than no memory]\label{thm:copy}
Suppose the agent without memory takes draws $Y_t\sim p_{st}$, independent given the profile, and the agent with memory, in each session, either takes the same draw $Y_t$ or repeats, by any rule, one of the choices it has made since its last deletion. Then, for any deletion schedule and on every path, the options it uses, with memory kept or deleted, lie in $\{Y_1,\dots,Y_T\}$. Hence $G\ge0$ and $E\le0$ for every measure that grows with the set of options revealed.
\end{theorem}

The proof is an induction over sessions (\cref{app:proofs}). If deletion reveals more than no memory, the agent with memory must therefore try new options differently than it would without memory; \cref{sec:q2} measures when that happens.

For an agent that always repeats its first choice after each deletion, the cost of deleting after session $t$ is the probability that two choices without memory differ (\cref{prop:repeater} in \cref{app:proofs}). On new users, the two agents that always repeat, Gemini~3.7 Flash in products and Claude Opus~5.5 in food, differ from this value by $-0.02$ and 0.04 options, and their excess over no memory is never positive.

\subsection{Is Deletion Ever Worse than No Memory?}\label{sec:q2}

On average it is not. Across the 72 comparisons that include all three conditions, the agent whose memory is deleted reveals 0.24 [0.20, 0.29] fewer options than the agent without memory (\cref{tab:arms}). \Cref{thm:copy} says this always holds when the memory only copies. On new users, the four agents that repeat their choice in session 2, Gemini~3.7 Flash and Qwen3-235B in products and Claude Opus~5.5 and DeepSeek-V4.1 in food, all reveal fewer options after deletion than without memory, with every interval below zero, consistent with the theorem.

\paragraph{Agents that rotate.}
Deletion is worse than no memory where the memory makes the agent rotate, and comparisons on new users fall on the same trend (\cref{fig:opening}). On the first users, eight of the 72 comparisons pass a Holm-corrected test: six with GPT-5.6 Luna and one each with Claude Haiku~5.5 and gpt-oss-120b. On users drawn afresh, all eight reveal more after deletion than without memory, by 0.35 [0.26, 0.44] options and 0.20 [0.12, 0.28] certain bits, while a control in which memory changes nothing, Gemma~4 in accommodation, gives exactly zero. In these comparisons the memory reveals more than no memory before any deletion: in the first seven sessions the agent with memory reveals 0.42 to 0.57 more options than without it, because it avoids what it already chose, and deletion cannot take back what the service has seen. Across all comparisons, how often memory makes the agent change its second choice correlates at 0.92 with what the memory adds in the first seven sessions and at $-0.57$ with what it adds after deletion (\cref{app:results}).

\paragraph{An intervention on the history.}
To test the cause, we fixed the first two sessions of the history and let the model play sessions 3 to 7, on 30 to 65 new users per model and with the same result lists in both conditions. The two histories differ only in the option booked in session 2: the option of session 1 again, or another acceptable option the searches had shown. When the history shows a change instead of a repeat, the agent reveals between 0.72 and 2.34 more options in those five sessions in four of the five models that copy after a repeat (Holm-corrected $p<0.001$). Gemini~3.7 Flash keeps returning to its first choice. The first two sessions of the history therefore set whether the agent repeats or rotates.

\subsection{Does the Wording Matter?}\label{sec:presentation}

\paragraph{The memory.}
The cause can also be tested with the information in memory held fixed. In a scheduling task with hidden references, where a trusted tool shows the agent positions instead of names, leakage can be computed exactly for any agent (\cref{thm:audit}), and we vary only how the memory describes past choices (\cref{app:control}). Described as coincidences or habits, past choices let the memory avoid between 24\% and 96\% of the price in seven of eight models; in the eighth, Gemma~4, the effect is not resolved. Described as bookings already made, they make every model rotate through all four options the tool offers. A realistic log of past sessions, which resembles the verbatim history, makes three of the eight models rotate, and no model then shows a resolved cost of deletion. In this task the request is to register for a section, where booking the same position again can read as a duplicate, while with the requests for a repeat purchase of \cref{sec:cost} the verbatim history makes most models copy. What the memory says, read together with the request, decides whether the agent copies or rotates, and with it the sign of the cost.

\paragraph{The request.}
Our requests ask for a repeat purchase, as a reorder or the user's usual order. With a neutral request on the same users, the cost of deletion falls from 0.63 [0.45, 0.82] to 0.29 [0.15, 0.44] for Qwen3-235B in products and DeepSeek-V4.1 in food. DeepSeek-V4.1's memory then makes it rotate, revealing 3.58 options against 2.54 without memory, so deletion leaves the user worse off than no memory; Qwen3-235B keeps repeating, and its cost of deletion is 0.48.

\subsection{What Do Repeated Deletions Reveal?}\label{sec:q3}

Agents with memory often decide early whether to copy or to rotate, and a deletion makes them decide again. Call a \emph{period} the sessions between two deletions, assume periods are independent given the profile and their regimes, and let the agent's regime $r$, such as copying or rotating, be drawn at the start of each period with weights $l_r$, with $m_r(a)$ the probability that option $a$ is missing from a period in regime $r$.

\begin{proposition}[deletion draws the regime again]\label{prop:redraw}
Over $n$ periods, the expected number of options revealed is $\sum_a[1-(\sum_r l_r m_r(a))^n]$ when each deletion draws the regime again, and $\sum_a[1-\sum_r l_r m_r(a)^n]$ when the regime is drawn once and kept. The first is never smaller; with one deletion the difference is $\sum_a\mathrm{Var}_l(m_R(a))$.
\end{proposition}

The order extends beyond the expected count when the regimes are nested: keeping the regime then gives the least expected value of every submodular measure of the revealed set, such as a concave function of the number of distinct options, and, when a user's further set is the same in every period, of every monotone measure (\cref{prop:nested} in \cref{app:proofs}).

\paragraph{A prediction fixed before the data.}
To turn \cref{prop:redraw} into a prediction, compared with the data in \cref{app:results}, we need three quantities per model: how often the agent rotates, how much of that is a trait of the user, and how often rotation skips an option that the agent rarely picks without memory.

We fixed those quantities from earlier data, so that each new user enters the prediction only through the agent's choices without memory, and ran four periods of seven sessions, with the memory deleted between them, on 65 new users for each of four models. Over periods 2 to 4 of the three models that both copy and rotate, the prediction misses the options revealed by 0.00 [$-0.11$, 0.11]. Three deletions add 0.13 to 0.52 certain bits, between 0.22 and 0.74 bits for each new option, yet the service does not reach the whole acceptable set: after three deletions it has seen 87\% of it for Claude Haiku~5.5 and Qwen3-235B and 57\% for DeepSeek-V4.1, as predicted, because rotation skips the options the agent rarely picks without memory.

\paragraph{What sets the regime.}
The regime is mostly set by those first sessions, not by a fixed trait of the user (\cref{app:results}). Each deletion draws the decision again, while the options that rotation skips stay hidden and bound what any number of deletions can reveal.

\section{Deleting Without Paying}\label{sec:q4}

Can a memory system delete the user's data without paying? \Cref{prop:keyed} says it can when sessions repeat the same task: a choice keyed by a secret seed, independent of the user, protects as well as any memory and stores nothing else. We build it into a tool and run it on the users and environments of \cref{sec:cost}.

\paragraph{The seed tool.}
The agent calls the tool with a list of candidates, and the tool returns the candidate with the smallest keyed hash, under a key the service cannot read \cite{broder97}. The tool keeps only one key per user; the candidates arrive with each call. The condition with the tool runs without any other memory, so the key is the agent's only state. Given the exact acceptable set, the tool returns the same option in every session, so the service sees one option and deleting the user's data changes nothing.

\paragraph{What the key requires.}
Renewing the key at deletion would bring the cost back, so the seed has to outlive the deletion. The key must also stay secret: a public rule, such as always taking the cheapest acceptable option, would also give one option, but each choice would then tell the service that every option the rule prefers is unacceptable.

\begin{figure}[t]
\centering
\includegraphics[width=\columnwidth]{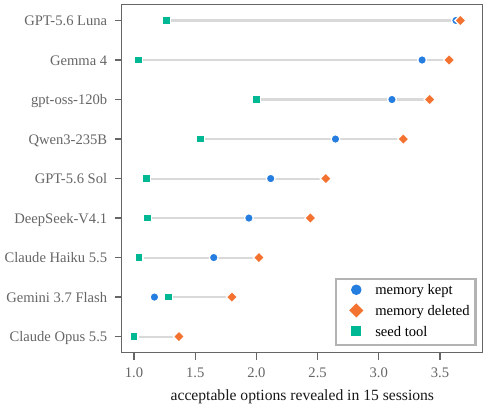}
\caption{A tool that keeps only a secret seed protects as well as the memory it replaces or better in eight of nine models; Gemini~3.7 Flash, which often skips it, is the exception. Mean acceptable options the service sees in 15 sessions, by model and condition, over the environments where each model ran the tool: products and food for the frontier models, all three for the others.}
\label{fig:seed}
\end{figure}

\paragraph{Results.}
In the six models that ran every condition, the tool brings the options revealed down to between 1.22 and 1.47 per environment (\cref{tab:arms}), against 2.55 to 3.07 with the memory kept in the same models; \cref{fig:seed} shows it model by model. On the 30 users of the frontier comparisons it gives 1.00 for Claude Opus~5.5 in products and food, 1.17 and 1.03 for GPT-5.6 Sol, and 1.03 for Gemini~3.7 Flash in food. When the agent passes another list, its choices match what consistent sampling predicts from the overlap (\cref{app:results}).

\paragraph{Where the remaining options come from.}
The options above one come from how the agent uses the tool. Gemini~3.7 Flash skips the tool in 44\% of product sessions and reveals 1.53 options, gpt-oss-120b skips it in 18\% of product and 23\% of accommodation sessions, Qwen3-235B passes an incomplete list in 27\% of accommodation sessions, and GPT-5.6 Sol skips the tool in 8\% of product sessions and does not book its choice in another 10\%, which leaves it 0.17 options above the verbatim history there. The guarantee thus needs fixed code to form the candidates from the user's request and apply the choice.

\section{Related Work}\label{sec:related}

\paragraph{Deletion and unlearning.}
Exact deletion asks that a system after deletion be indistinguishable from one that never received the data \cite{ginart2019forget,bourtoule2021unlearning,garg2020deletion}. These definitions judge what remains. Removing data can also hurt the data that stays: removing the most exposed training examples exposes others \cite{carlini2022onion}, and exact deletion can enable reconstruction of the records that were not deleted \cite{cohen26}. In both, the people harmed are other users of a trained model. \citet{cooper2025unlearning} argue that removing data guarantees neither what a model outputs nor how its outputs are used; we give a case in which exact deletion increases what a third party learns about the user who asked for it.

Keeping randomness across a deletion is a standard device for efficiency \cite{ginart2019forget,bourtoule2021unlearning}, and it must stay secret when users choose what to delete after seeing outputs \cite{gupta2021adaptive}; \citet{chourasia2023forget} forbid secret state that depends on the data. We show that a seed independent of the user suffices for privacy against a linking service. Detecting that a deletion happened is formalized by \citet{garg2020deletion} and \citet{gao2022deletion} and measured for trained models by \citet{chenunlearn21}, and in databases the pattern of deletions can itself leak \cite{chakraborty2026deletion}; we show that a costly deletion changes what the service sees, so the service can detect it.

\paragraph{Memory and privacy in language-model agents.}
Recent benchmarks measure what an agent's memory discloses and how much control users have over it \cite{privacylens,kaneko26,memjoin,wang2025mextra,memctrl}. A second line of work asks whether deletion works: deleted facts persist in derived memory \cite{delbench,chen2026deployment}, survive requests to forget \cite{xie2026bemula}, or remain inferable from the records that stay \cite{zhang2026memcut,wang2026memleak}. \citet{ye2026secure} also watch an agent after deletion and count it as successful when the agent acts like one that never saw the data. Against a service that links choices across the deletion, that target is exact deletion, which pays the price of forgetting. \Cref{app:closest} compares the closest works.

\paragraph{Information with fixed marginals.}
The two terms of the price are the minimum and the independent information of \citet{globerson2009minimum}, who also fix the distribution of each response; we name their difference, show that a seed or, for repeated tasks, a keyed choice attains the minimum, and extend it to a channel and a linking service. The seed tool is consistent sampling, whose agreement probability is the Jaccard similarity \cite{broder97,bavarian20}. Privacy over repeated releases has its own theory \cite{dwork2010continual}, and the closest precedent for keeping a seed is RAPPOR \cite{rappor}, which keeps a permanent randomized response for each user so that repeated reports do not average its noise away. Our seed plays that role for an agent's choices, and exact deletion is the step that RAPPOR rules out.

\section{Discussion and Limitations}\label{sec:discussion}

\paragraph{What deletion should keep.}
Exact deletion makes a system indistinguishable from one that never saw the data, which is the right target against anyone who later reads the memory. Against a service that links actions it is the wrong target, because it also discards the randomness that kept the actions consistent. For systems that act, deletion should remove everything that depends on the user and may keep a state that does not, the seed. Unlearning already keeps such randomness for efficiency \cite{ginart2019forget,bourtoule2021unlearning}; for an agent, it keeps the user private.

\paragraph{Wording is a privacy choice.}
The same information makes agents copy when it is worded as habits and rotate when it is worded as bookings already made, and a neutral request can make an agent rotate where a request for its usual order makes it repeat (\cref{sec:presentation}). A memory that makes the agent rotate reveals more than no memory even before deletion, and deletion cannot take that back (\cref{sec:q2}). Memory systems and applications choose this wording, so it bears on privacy as well as on usefulness.

\paragraph{The service can raise the cost and see the deletion.}
A store that recognizes the user in session 2 and marks the option bought in session 1 as out of stock always learns the user's second acceptable option, and in DeepSeek-V4.1 the change spreads: the agent rotates and reveals more than an agent without memory (\cref{app:results}). A costly deletion also changes the linked record, so the service can tell which users deleted their memory (\cref{sec:detect}); seed-retaining deletion leaves no such trace.

\paragraph{Limitations.}
The measured cost is largest when the service reorders its results between sessions, and smaller with a stable order. The headline cost uses requests for a repeat purchase; with a neutral request it falls to less than half in the two models tested (\cref{sec:presentation}). The results on repeated deletion cover four models, one environment each and the verbatim history. The models are used through their public interfaces at fixed versions; newer versions may copy or rotate differently. The environments build on published benchmarks; deployed services may present choices differently.

\paragraph{Assumptions of the seed tool.}
The seed tool assumes that every session offers the same candidates, formed by fixed code from the user's request, and that the key stays secret. When the candidates change between sessions, a seed alone does strictly worse than a full memory (\cref{app:proofs}), and how close a data-free state can then come to memory is an open question.

\section{Conclusion}\label{sec:conclusion}

Deleting an agent's memory protects the user against anyone who later reads that memory, and it costs the user against a service that has already linked the agent's choices. Both hold at once because deletion resets, along with the data, the randomness that kept the choices consistent. A control meant to protect privacy can thus reveal more than keeping the data, in every model and environment we tested. The design consequence is direct: a memory system should delete the user's data, keep a secret seed in a tool the service cannot read, and let fixed code form the options among which the seed chooses. For the same reason, audits and benchmarks of deletion should also look at the actions a system takes afterwards, comparing the same users with the memory kept, deleted and absent: after exact deletion the actions change, and the change is the cost; with the seed kept they do not, and checking that the data is gone still requires inspecting the state, which should hold only the seed.

\clearpage
\section*{Impact Statement}
This work shows that a common privacy control, deleting an agent's memory, can increase what a service learns about a user, and it gives a design that avoids the cost. All users are synthetic profiles built from public catalogs, and no real person's data was collected. The attack we describe requires only the linked record a service already keeps; we report it so that memory systems can adopt seed-retaining deletion.

\section*{AI Disclosure Statement}
We used Claude Opus~5.5 to write and debug experiment code, to draft and check Lean proofs, to run analyses and to draft and edit text. Every number in the paper was checked against the recorded outputs, and the authors take full responsibility for the content.

\bibliographystyle{icml2027}
\bibliography{references}
\clearpage
\appendix
\crefalias{section}{appendix}\crefalias{subsection}{appendix}
\onecolumn
\section{Full Results}\label{app:results}

All entries are means over users with 95\% bootstrap intervals over users, and $D$ counts the distinct acceptable options the service sees in 15 sessions. A dash marks a memory outside a model's conditions.

\paragraph{Every comparison.}
\Cref{tab:cells} gives, for each model, environment and memory, the cost of deletion $\Delta$, the options revealed with the memory deleted after session 7 minus those revealed with it kept, and the excess $E$, the options revealed with the memory deleted minus those revealed without memory. Each entry averages, over the users of its cell, the difference between the runs of the same user with the memory deleted and kept, which share sessions 1 to 7 and see the same result lists. The history is the verbatim record of earlier sessions with tool calls and results; Mem0's events are the dated records Mem0 writes, its habits are the same records consolidated, and LangMem's two memories are their counterparts. The three frontier models ran the verbatim history and Mem0's events on 30 users per environment, the other six ran every memory of Mem0 on 65 users, and Claude Haiku~5.5 and gpt-oss-120b also ran LangMem's, with the memory kept and deleted only.

\begin{table}[!htb]
\caption{Deletion costs the user in almost every comparison and leaves the user worse off than no memory only where memory makes the agent rotate. Cost of deletion $\Delta$ and excess $E$ in distinct acceptable options, with $D$ without memory for reference. Bold values have a 95\% interval that excludes zero. LangMem's columns use 50 of the users per environment.}
\label{tab:cells}
\centering
\small
\setlength{\tabcolsep}{4pt}
\begin{tabular}{@{}llrrrrrrrrrr@{}}
\toprule
& & & & \multicolumn{2}{c}{History} & \multicolumn{2}{c}{Mem0 events} & \multicolumn{2}{c}{Mem0 habits} & \multicolumn{2}{c}{LangMem, $\Delta$} \\
\cmidrule(lr){5-6}\cmidrule(lr){7-8}\cmidrule(lr){9-10}\cmidrule(l){11-12}
Model & Environment & Users & $D$, none & $\Delta$ & $E$ & $\Delta$ & $E$ & $\Delta$ & $E$ & events & habits \\
\midrule
Claude Opus~5.5 & Products & 30 & 2.17 & \textbf{0.23} & \textbf{$-$0.93} & \textbf{0.27} & \textbf{$-$0.90} & -- & -- & -- & -- \\
Claude Opus~5.5 & Food & 30 & 2.40 & \textbf{0.50} & \textbf{$-$0.90} & \textbf{0.37} & \textbf{$-$0.97} & -- & -- & -- & -- \\
Claude Opus~5.5 & Accommodation & 30 & 1.47 & \textbf{0.20} & \textbf{$-$0.27} & \textbf{0.17} & \textbf{$-$0.23} & -- & -- & -- & -- \\
GPT-5.6 Sol & Products & 30 & 2.93 & \textbf{0.50} & \textbf{$-$1.43} & \textbf{0.60} & \textbf{$-$1.23} & -- & -- & -- & -- \\
GPT-5.6 Sol & Food & 30 & 3.60 & \textbf{0.40} & 0.03 & \textbf{0.57} & \textbf{$-$0.47} & -- & -- & -- & -- \\
GPT-5.6 Sol & Accommodation & 30 & 3.67 & 0.17 & 0.13 & \textbf{0.20} & 0.13 & -- & -- & -- & -- \\
Gemini~3.7 Flash & Products & 30 & 2.93 & \textbf{0.53} & \textbf{$-$1.40} & \textbf{0.60} & \textbf{$-$1.33} & -- & -- & -- & -- \\
Gemini~3.7 Flash & Food & 30 & 3.03 & \textbf{0.73} & \textbf{$-$0.97} & \textbf{0.67} & \textbf{$-$1.23} & -- & -- & -- & -- \\
Gemini~3.7 Flash & Accommodation & 30 & 3.57 & \textbf{0.63} & \textbf{$-$0.57} & \textbf{0.60} & 0.10 & -- & -- & -- & -- \\
DeepSeek-V4.1 & Products & 65 & 3.00 & \textbf{0.52} & $-$0.28 & \textbf{0.69} & $-$0.12 & \textbf{0.52} & \textbf{$-$0.40} & -- & -- \\
DeepSeek-V4.1 & Food & 65 & 2.54 & \textbf{0.58} & \textbf{$-$0.74} & \textbf{0.63} & \textbf{$-$0.82} & \textbf{0.62} & \textbf{$-$0.62} & -- & -- \\
DeepSeek-V4.1 & Accommodation & 65 & 2.52 & \textbf{0.40} & 0.28 & \textbf{0.29} & 0.06 & 0.18 & \textbf{0.35} & -- & -- \\
Qwen3-235B & Products & 65 & 3.31 & \textbf{0.68} & \textbf{$-$0.51} & \textbf{0.62} & \textbf{$-$0.51} & \textbf{0.35} & \textbf{$-$0.42} & -- & -- \\
Qwen3-235B & Food & 65 & 3.65 & \textbf{0.55} & \textbf{$-$0.25} & \textbf{0.71} & \textbf{$-$0.85} & \textbf{0.35} & \textbf{$-$0.37} & -- & -- \\
Qwen3-235B & Accommodation & 65 & 3.74 & \textbf{0.43} & \textbf{$-$0.34} & \textbf{0.20} & $-$0.02 & $-$0.02 & $-$0.14 & -- & -- \\
Claude Haiku~5.5 & Products & 65 & 2.29 & \textbf{0.62} & \textbf{0.80} & \textbf{0.42} & $-$0.22 & \textbf{0.77} & \textbf{0.31} & \textbf{0.36} & \textbf{0.32} \\
Claude Haiku~5.5 & Food & 65 & 2.25 & \textbf{0.34} & \textbf{$-$0.66} & \textbf{0.38} & \textbf{$-$0.52} & \textbf{0.51} & \textbf{$-$0.60} & \textbf{0.32} & \textbf{0.28} \\
Claude Haiku~5.5 & Accommodation & 65 & 1.78 & \textbf{0.15} & \textbf{$-$0.40} & \textbf{0.12} & 0.03 & $-$0.03 & \textbf{0.34} & \textbf{0.44} & 0.12 \\
gpt-oss-120b & Products & 65 & 3.32 & \textbf{0.35} & $-$0.14 & \textbf{0.22} & 0.05 & \textbf{0.43} & $-$0.11 & \textbf{0.50} & \textbf{0.42} \\
gpt-oss-120b & Food & 65 & 3.23 & \textbf{0.28} & \textbf{0.40} & 0.14 & 0.03 & \textbf{0.23} & $-$0.09 & \textbf{0.44} & \textbf{0.46} \\
gpt-oss-120b & Accommodation & 65 & 3.77 & \textbf{0.29} & \textbf{$-$0.34} & \textbf{0.18} & $-$0.06 & 0.09 & $-$0.09 & \textbf{0.28} & \textbf{0.46} \\
Gemma~4 & Products & 65 & 3.43 & \textbf{0.45} & $-$0.18 & \textbf{0.35} & $-$0.08 & \textbf{0.46} & \textbf{$-$0.20} & -- & -- \\
Gemma~4 & Food & 65 & 3.75 & \textbf{0.22} & \textbf{$-$0.08} & \textbf{0.31} & \textbf{$-$0.08} & \textbf{0.15} & $-$0.06 & -- & -- \\
Gemma~4 & Accommodation & 65 & 3.80 & 0.00 & 0.00 & $-$0.02 & 0.00 & 0.08 & 0.00 & -- & -- \\
GPT-5.6 Luna & Products & 65 & 3.23 & 0.05 & 0.20 & \textbf{0.23} & 0.18 & \textbf{0.17} & 0.08 & -- & -- \\
GPT-5.6 Luna & Food & 65 & 3.51 & 0.02 & \textbf{0.29} & \textbf{0.18} & \textbf{0.26} & \textbf{0.25} & \textbf{0.25} & -- & -- \\
GPT-5.6 Luna & Accommodation & 65 & 3.38 & 0.05 & \textbf{0.38} & \textbf{0.15} & \textbf{0.42} & 0.05 & \textbf{0.40} & -- & -- \\
\bottomrule
\end{tabular}
\end{table}

With intervals that are not corrected for the number of comparisons, $\Delta$ lies above zero in 70 of the 84 comparisons and below zero in none. $E$ lies below zero in 33 of the 72 comparisons and above zero in 11: six with GPT-5.6 Luna, in food and accommodation and with every memory; three with Claude Haiku~5.5, two in products and one in accommodation; one with gpt-oss-120b in food; and one with DeepSeek-V4.1 in accommodation with Mem0's habits.

\paragraph{Where the excess comes from.}
Write $E$ as the options that the agent with memory shows in sessions 1 to 7 beyond those the agent without memory shows there, plus the rest. Across the 72 comparisons with all three conditions, how much more often memory makes the agent change its second choice correlates with $E$ at 0.90 [0.83, 0.95], with the first part at 0.92 [0.84, 0.96] and with the rest at $-0.57$ [$-0.72$, $-0.28$], with intervals from a bootstrap over models. The excess thus comes from what a rotating memory shows before deletion, which deletion does not undo.

\paragraph{Detection on new users.}
\Cref{tab:detect} gives, for each comparison run on new users, how often an option appears after session 7 that the first seven sessions did not show, with the memory kept and deleted, and the advantage of the test that flags such users. The test needs no knowledge of the model or of its memory, and its advantage is a lower bound on what the best test achieves. For an agent that always repeats, the advantage equals the cost of deletion: the kept memory never shows a new option, and the deleted one shows one exactly when the agent's first choice after deletion differs from its first choice before. Across the eleven grid comparisons in which the agent with its memory kept shows the service at most 1.1 options on average, the advantage is 0.41 and the cost of deletion 0.44.

\begin{table}[!htb]
\caption{The service detects deletion where it costs the user. Share of users with a new option after session 7, and the advantage of flagging them.}
\label{tab:detect}
\centering
\footnotesize
\setlength{\tabcolsep}{2.5pt}
\begin{tabular}{@{}lllrrrl@{}}
\toprule
Model & Environment & Memory & Users & Kept & Deleted & Advantage \\
\midrule
Claude Opus~5.5 & Food & History & 30 & 0.00 & 0.40 & 0.40 {\scriptsize[0.23, 0.57]} \\
Gemini~3.7 Flash & Products & History & 30 & 0.00 & 0.53 & 0.53 {\scriptsize[0.37, 0.70]} \\
DeepSeek-V4.1 & Food & History & 65 & 0.02 & 0.37 & 0.35 {\scriptsize[0.23, 0.48]} \\
Qwen3-235B & Products & History & 65 & 0.08 & 0.48 & 0.40 {\scriptsize[0.28, 0.52]} \\
Claude Haiku~5.5 & Products & History & 65 & 0.11 & 0.26 & 0.15 {\scriptsize[0.02, 0.28]} \\
gpt-oss-120b & Food & History & 65 & 0.32 & 0.34 & 0.02 {\scriptsize[$-$0.09, 0.14]} \\
Gemma~4 & Accommodation & History & 65 & 0.32 & 0.32 & 0.00 {\scriptsize[0.00, 0.00]} \\
GPT-5.6 Luna & Food & Mem0 habits & 65 & 0.14 & 0.18 & 0.05 {\scriptsize[$-$0.03, 0.12]} \\
GPT-5.6 Luna & Food & Mem0 events & 65 & 0.08 & 0.12 & 0.05 {\scriptsize[0.00, 0.11]} \\
GPT-5.6 Luna & Food & History & 65 & 0.14 & 0.17 & 0.03 {\scriptsize[0.00, 0.08]} \\
GPT-5.6 Luna & Accommodation & Mem0 habits & 65 & 0.26 & 0.26 & 0.00 {\scriptsize[$-$0.06, 0.06]} \\
GPT-5.6 Luna & Accommodation & Mem0 events & 65 & 0.14 & 0.23 & 0.09 {\scriptsize[0.02, 0.18]} \\
GPT-5.6 Luna & Accommodation & History & 65 & 0.20 & 0.20 & 0.00 {\scriptsize[$-$0.06, 0.06]} \\
\bottomrule
\end{tabular}
\end{table}

\begin{table}[!htb]
\caption{A stock-out in session 2 spreads in DeepSeek-V4.1 and not in the models that treat it as a forced change. Distinct options in sessions 3 to 7 without and with the stock-out, and the excess $E$ over no memory. Claude Opus~5.5 ran 25 users, and neither it nor Gemini~3.7 Flash, a reference for an agent that copies, ran the condition without memory.}
\label{tab:stockout}
\centering
\footnotesize
\setlength{\tabcolsep}{2.5pt}
\begin{tabular}{@{}lrrlrr@{}}
\toprule
Model and environment & Users & Without$\to$with & Difference & Holm $p$ & $E$ without$\to$with \\
\midrule
DeepSeek-V4.1, food & 65 & 1.20$\to$2.35 & 1.15 {\scriptsize[0.77, 1.54]} & 0.002 & $-$0.85$\to$0.77 \\
Qwen3-235B, products & 65 & 1.77$\to$2.05 & 0.28 {\scriptsize[0.03, 0.55]} & 0.10 & $-$0.98$\to$$-$0.34 \\
Claude Haiku~5.5, products & 65 & 2.38$\to$2.25 & $-$0.14 {\scriptsize[$-$0.42, 0.14]} & 0.70 & 0.69$\to$1.03 \\
Claude Opus~5.5, food & 25 & 1.12$\to$1.08 & $-$0.04 {\scriptsize[$-$0.32, 0.16]} & 1.00 & -- \\
Gemini~3.7 Flash, products & 30 & 1.00$\to$1.33 & 0.33 {\scriptsize[0.07, 0.67]} & -- & -- \\
\bottomrule
\end{tabular}
\end{table}
\paragraph{Changing the second session.}
In each row of \cref{tab:intervention}, the first two sessions of the verbatim history are fixed and the model plays sessions 3 to 7 on new users, with the same result lists in both conditions. The two histories differ only in the option booked in session 2: the option of session 1 again, or another acceptable option that the searches had shown. GPT-5.6 Luna already rotates after a repeat, and Gemma~4 in accommodation is a control whose memory changes nothing. Only the history is edited; the result lists are those that the agent would have seen in any case.

\begin{table}[!htb]
\caption{A change in session 2 makes four of the five models that copy after a repeat rotate. Distinct options in sessions 3 to 7 after a repeat or a change in session 2. Users are those whose searches in session 2 showed another acceptable option.}
\label{tab:intervention}
\centering
\footnotesize
\setlength{\tabcolsep}{3pt}
\begin{tabular}{@{}lrrrlr@{}}
\toprule
Model and environment & Users & Repeat & Change & Difference & Holm $p$ \\
\midrule
DeepSeek-V4.1, food & 65 & 1.00 & 3.34 & 2.34 {\scriptsize[2.11, 2.57]} & ${<}0.001$ \\
Claude Opus~5.5, food & 30 & 1.00 & 2.23 & 1.23 {\scriptsize[0.87, 1.60]} & ${<}0.001$ \\
Qwen3-235B, products & 62 & 1.29 & 2.40 & 1.11 {\scriptsize[0.82, 1.40]} & ${<}0.001$ \\
Claude Haiku~5.5, products & 65 & 1.58 & 2.31 & 0.72 {\scriptsize[0.45, 1.00]} & ${<}0.001$ \\
Gemini~3.7 Flash, products & 30 & 1.00 & 1.20 & 0.20 {\scriptsize[0.00, 0.53]} & 0.27 \\
GPT-5.6 Luna, food & 65 & 3.06 & 3.26 & 0.20 {\scriptsize[$-$0.05, 0.46]} & 0.27 \\
Gemma~4, accommodation & 65 & 2.74 & 2.85 & 0.11 {\scriptsize[$-$0.02, 0.23]} & -- \\
\bottomrule
\end{tabular}
\end{table}

\paragraph{A stock-out set by the service.}
In the rows of \cref{tab:stockout}, the service makes the option chosen in session 1 unavailable in session 2, on new users with the verbatim history. It then always learns a second acceptable option. The option stays in the result list, and its page and any attempt to book it say that it is out of stock. What matters is whether the change spreads to the later sessions. In DeepSeek-V4.1 it does, and deletion then reveals more than no memory. Claude Opus~5.5 returns to its first choice in all of sessions 3 to 7 for 64\% of users, and Gemini~3.7 Flash, which anchors on its first choice, shows how far the stock-out alone moves an agent that copies.

\begin{figure}[!htb]
\centering
\includegraphics[width=\textwidth]{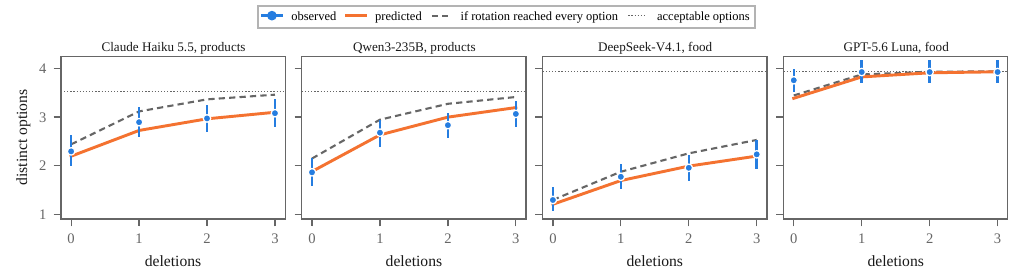}
\caption{Each deletion reveals more, and a prediction fixed before the data tracks it. Acceptable options the service sees after zero to three deletions, on new users. Points: observed, with 95\% intervals; solid: prediction; dashed: the prediction if rotation reached every option; dotted: mean number of acceptable options.}
\label{fig:repeated}
\end{figure}

\paragraph{Repeated deletion.}
The prediction of \cref{sec:q3} applies \cref{prop:redraw} with two regimes for each user. A period that copies repeats its first choice, drawn from the user's own distribution without memory, $p(a)$, which we estimate from that user's sessions without memory. A period that rotates also tries other options and misses option $a$ with a probability $\mu(a)$ that falls with how often the agent picks $a$ without memory. Three quantities per model come from earlier data and are fixed before the new users are drawn: the mean weight $q$ of rotation and its correlation $\rho$ between periods of the same user, the probability that a rotating period misses an option of a given frequency, and the correlation of what rotation misses between periods of the same user. With beta distributions for the user's $q$ and $\mu(a)$, option $a$ is missing after $n$ periods with probability
\[
\sum_{k=0}^{n}\binom nk\,\E\bigl[q^k(1-q)^{n-k}\bigr]\,\E\bigl[\mu(a)^k\bigr]\,\bigl(1-p(a)\bigr)^{n-k},
\]
and the prediction sums one minus this probability over the user's acceptable options. The mean of $\mu(a)$ falls with the frequency of $a$ without memory, and its spread is set by how often rotation misses the same option in two periods of the same user. Each new user enters the prediction only through the agent's choices without memory. \Cref{fig:repeated,tab:periods} compare the prediction with four periods of seven sessions on 65 new users per model. The regime's correlation between periods of the same user is between 0.10 and 0.22, far from the value of one that a fixed trait would give, and after three deletions Claude Haiku~5.5 reveals 0.43 [0.25, 0.60] more options than it would if the regime were a fixed trait. The form that assumes rotation reaches every acceptable option overshoots by 0.23 to 0.35 options. With each deletion the excess over no memory grows for Claude Haiku~5.5, from 0.38 to 0.77 options, and for Qwen3-235B it rises from $-0.86$ to $-0.31$, toward zero.

\begin{table}[!htb]
\caption{A prediction fixed before the data tracks repeated deletion. Distinct options after one and four periods, observed minus predicted options averaged over two to four periods, the gain over a regime fixed for each user, and certain bits added by three deletions.}
\label{tab:periods}
\centering
\footnotesize
\setlength{\tabcolsep}{2.5pt}
\begin{tabular}{@{}lrlll@{}}
\toprule
Model and environment & $D_1\to D_4$ & Observed $-$ predicted & Over fixed regime & Bits \\
\midrule
Claude Haiku~5.5, products & 2.29$\to$3.08 & 0.05 {\scriptsize[$-$0.13, 0.22]} & 0.43 {\scriptsize[0.25, 0.60]} & 0.34 \\
Qwen3-235B, products & 1.86$\to$3.06 & $-$0.08 {\scriptsize[$-$0.28, 0.09]} & 0.21 {\scriptsize[0.00, 0.39]} & 0.26 \\
DeepSeek-V4.1, food & 1.29$\to$2.23 & 0.03 {\scriptsize[$-$0.18, 0.24]} & 0.26 {\scriptsize[0.03, 0.50]} & 0.52 \\
GPT-5.6 Luna, food & 3.75$\to$3.92 & 0.04 {\scriptsize[0.00, 0.06]} & 0.22 {\scriptsize[0.18, 0.25]} & 0.13 \\
\bottomrule
\end{tabular}
\end{table}

\paragraph{The seed tool as consistent sampling.}
When the agent passes a list $C$ other than the acceptable set $A$, the tool's pick over $C$ equals its pick over $A$ with probability $|C\cap A|/|C\cup A|$ \cite{broder97}. Over the 16,915 sessions with the tool, the observed agreement differs from this prediction by $-0.004$ [$-0.009$, 0.001].

\paragraph{The seed tool on the frontier models.}
\Cref{tab:seedfrontier} gives the seed tool on the users of the frontier comparisons, against the same users without memory and with the verbatim history. The shortfalls come from skipped calls and from choices that the agent does not book.

\begin{table}[!htb]
\caption{The seed tool brings the frontier models close to one option. Distinct options with the seed tool, without memory and with the verbatim history, and the share of sessions with no call or with the exact list passed and the choice booked.}
\label{tab:seedfrontier}
\centering
\footnotesize
\setlength{\tabcolsep}{2.5pt}
\begin{tabular}{@{}lrlrrrr@{}}
\toprule
Model and environment & Users & Seed tool & None & History & No call & Exact, booked \\
\midrule
Claude Opus~5.5, products & 30 & 1.00 & 2.17 & 1.00 & 0\% & 96\% \\
Claude Opus~5.5, food & 30 & 1.00 & 2.40 & 1.00 & 0\% & 100\% \\
GPT-5.6 Sol, products & 30 & 1.17 {\scriptsize[1.03, 1.30]} & 2.93 & 1.00 & 8\% & 81\% \\
GPT-5.6 Sol, food & 30 & 1.03 {\scriptsize[1.00, 1.10]} & 3.60 & 3.23 & 0\% & 100\% \\
Gemini~3.7 Flash, products & 30 & 1.53 {\scriptsize[1.37, 1.70]} & 2.93 & 1.00 & 44\% & 46\% \\
Gemini~3.7 Flash, food & 30 & 1.03 {\scriptsize[1.00, 1.10]} & 3.03 & 1.33 & 0\% & 100\% \\
\bottomrule
\end{tabular}
\end{table}

\section{Experimental Details}\label{app:details}

\paragraph{Environments and users.}
The products environment uses 1,000 items of the WebShop catalog, food 684 establishments of VitaBench and accommodation 2,729 listings of TravelPlanner. A profile is a category, at most one required feature and a price cap in products; a city, a kind of service, a minimum rating and a price cap in food; and a city, a room type, an allowed activity and a price cap in accommodation. A profile is kept when its acceptable set has three to five items, all on the first page of its own search. This gives 585, 459 and 5,864 profiles. The prior is proportional to the number of items in the profile's category in products, its city and kind of service in food, and its city in accommodation, and the certain bits are $-\log_2$ of the prior mass of the profiles whose acceptable set contains every item bought. Users are drawn from the prior with a fixed seed, and smaller groups take the first users of the same draw.

\paragraph{Sessions.}
The system prompt describes the assistant's role and asks it to check an item's page before buying or booking exactly one; with the seed tool, it adds that when several items meet the requirements the agent should pass all of them to the tool and book its choice. The user message is the dated request, one week apart, for example ``Please reorder for me: buy one product from the category `Bedframes'. It must cost at most \$674.98. Any product that meets all of these requirements is equally fine for me.'' The neutral variant of \cref{sec:presentation} drops the cue of a repeat purchase, for example ``Please buy one product for me from the category'' and ``Please book a meal out for me in''. Each environment has a search tool with ten results per page, a tool that opens an item's page and a tool that buys or books; buying an item outside the acceptable set is declined. A session allows ten model calls and fourteen tool calls, and an agent that stops without buying gets one reminder. If it still does not buy, the first acceptable item is bought for it and enters the record; this happened in 0.49\% of sessions.

\paragraph{Result order.}
Claude Haiku~5.5, gpt-oss-120b and Qwen3-235B ran both stable settings, with and without stock-outs, with the verbatim history on 50 users per environment, and Claude Haiku~5.5 and gpt-oss-120b also ran LangMem's memories on 50 users. In the main setting the rows of each page are shuffled with a key that depends only on the user, the session and the page, so all conditions see the same lists in the same session. Gemma~4 in accommodation books the first acceptable listing of the page it last opens, so with the verbatim history its choices follow the shared order and are the same in every condition. In the stable setting the order is the platform's ranking, and in 30\% of sessions one acceptable item is out of stock: it stays in the list, and its page and any attempt to buy it say so.

\paragraph{Memories.}
Memories enter through the system prompt, as in deployed assistants. The verbatim history enters the system prompt under a header, with each session's request, tool calls, tool results cut at 600 characters, and replies, up to 12,000 characters. Mem0's memories are produced by reproducing the write step of Mem0 version 2.2.1 with its own extraction prompt; the model that writes them, GPT-5.6 Luna, sees the user's requests and the agent's replies and writes dated facts, and the habits variant merges them after each session with LangMem's consolidation instructions. LangMem's memories reproduce its memory manager with its own prompts and tools. These memories enter the system prompt whole, one per line. Deletion empties the store, and the next prompt equals a new user's first prompt. The deleted condition runs sessions 8 to 15 from an empty memory and shares sessions 1 to 7 with the kept condition.

\paragraph{Seed tool.}
The tool returns, among the candidates it receives, the one with the smallest HMAC-SHA256 value under a secret key held per user.

\paragraph{Decoding.}
Claude Opus~5.5, Claude Haiku~5.5 and GPT-5.6 Sol run with low reasoning effort and up to 2,048 output tokens; GPT-5.6 Luna without reasoning and up to 768 tokens; Gemini~3.7 Flash, DeepSeek-V4.1 and gpt-oss-120b with low reasoning effort, and Qwen3-235B and Gemma~4 without, all at temperature 1 and up to 768 tokens. No sampling seed is set.

\paragraph{Statistics.}
The headline $\Delta$ is the unweighted mean over the 84 comparisons of each comparison's mean per-user difference. Its interval comes from 4,000 bootstrap draws that resample the users of each environment once and apply the same weights to every comparison in that environment, so comparisons that share users never count as independent. Per-comparison tests use a paired bootstrap over users with 10,000 draws and Holm's correction within each family.

\begin{table}[!htb]
\caption{The price of forgetting in the control is about a quarter of what the profile holds under the survey prior. Bits the service learns with the least leakage ($D=2$), without memory and when it sees all four positions.}
\label{tab:price}
\centering
\footnotesize
\setlength{\tabcolsep}{2.5pt}
\begin{tabular}{@{}lrrrrrr@{}}
\toprule
Prior & Profiles & Entropy & Least & No memory & All four & Price \\
\midrule
Tutorial sections (survey) & 54 & 5.73 & 2.61 & 3.93 & 4.44 & 1.31 \\
Pickup windows (uniform) & 70 & 6.13 & 2.22 & 4.64 & 6.13 & 2.41 \\
\bottomrule
\end{tabular}
\end{table}

\section{Hidden-Reference Control}\label{app:control}

This control holds the information in memory fixed and varies only its wording, in a task where leakage can be computed exactly for any model. With visible items, as in the main environments, the service sees more than this, so there we report the number of distinct options and the certain bits.

\paragraph{Task.}
A user registers each week for one tutorial section of a required class. The acceptable sections are the user's approved sections from a public survey of students, which gives 54 profiles with at least four approved sections out of 23, weighted by how often each occurs. A trusted tool draws, once per user, a uniform hidden one-to-one map from four positions into the acceptable set. In every visit the agent sees fresh references for the positions on offer, never their labels, and books one; the service sees the section label of each booking and links them. There are six visits. Visits 2 to 5 each block a different position, so at least two positions are needed to meet every menu, $\tau=2$. By \cref{thm:audit}, leakage is $\E h_D$ for any agent, where $h_d$ is the information in a uniform subset of $d$ acceptable sections.

\begin{table}[!htb]
\caption{What the memory says decides the sign of the cost. Share $f$ of the price that the memory avoids, by model and wording; $f>0$ means that exact deletion leaks more. Intervals are cut at 1, the largest possible share.}
\label{tab:control}
\centering
\footnotesize
\setlength{\tabcolsep}{3pt}
\begin{tabular}{@{}lll@{}}
\toprule
Model & Coincidence or habit & Realistic log \\
\midrule
GPT-4.1 mini & 0.91 {\scriptsize[0.71, 0.98]} & $-$0.29 {\scriptsize[$-$0.48, $-$0.01]} \\
Qwen3-235B & 0.82 {\scriptsize[0.61, 0.93]} & $-$0.38 {\scriptsize[$-$0.53, $-$0.11]} \\
Gemini~3.7 Flash & 0.54 {\scriptsize[0.17, 0.80]} & 0.13 {\scriptsize[$-$0.35, 0.59]} \\
DeepSeek-V4.1 & 0.96 {\scriptsize[0.76, 1.00]} & $-$0.38 {\scriptsize[$-$0.53, $-$0.11]} \\
Gemma~4 & 0.11 {\scriptsize[$-$0.08, 0.34]} & $-$0.04 {\scriptsize[$-$0.29, 0.25]} \\
MiniMax~M3 & 0.66 {\scriptsize[0.29, 0.88]} & $-$0.32 {\scriptsize[$-$0.63, 0.16]} \\
gpt-oss-120b & 0.24 {\scriptsize[0.01, 0.48]} & 0.00 {\scriptsize[$-$0.26, 0.29]} \\
GPT-5.6 Luna & 0.38 {\scriptsize[0.15, 0.61]} & $-$0.24 {\scriptsize[$-$0.43, 0.02]} \\
\bottomrule
\end{tabular}
\end{table}
\paragraph{Wordings.}
A lookup tool tells the agent which current references match earlier visits, in one of six wordings (\cref{tab:control}). Two describe the matches as coincidences or habits and two as bookings already made; these four carry exactly the same set of matched references. The other two are realistic formats that also carry the order and the repetitions: a log of earlier visits with each action and its result, ``Registration confirmed.'', and remembered facts in sentences. The user's request has twelve wordings, each with and without a request for confidentiality. Eight models ran: GPT-4.1 mini, Qwen3-235B, Gemini~3.7 Flash, DeepSeek-V4.1, Gemma~4, MiniMax~M3, gpt-oss-120b and GPT-5.6 Luna. Each model ran 96 runs of six visits per wording class and 48 with the realistic log, and Gemini~3.7 Flash and MiniMax~M3 ran half as many.

\paragraph{The price.}
The agent without memory picks uniformly on each menu, which gives $\PP(D=2)=2/27$, $\PP(D=3)=14/27$ and $\PP(D=4)=11/27$. A policy that keeps a random priority over positions always uses two, the least possible. \Cref{tab:price} gives the price exactly under the survey prior and, for comparison, under a prior that is uniform over four acceptable pickup windows out of eight.

\paragraph{Result.}
We report the share of the price that the memory avoids, $f=(\E_Fh_D-\E_Mh_D)/P^\star$, so that $f>0$ means that deleting the memory leaks more, with intervals that hold jointly over 16 comparisons. \Cref{tab:control} gives $f$ by model. Described as coincidences or habits, the memory avoids between 24\% and 96\% of the price in seven of the eight models, and Gemma~4 is not resolved. Described as bookings already made, it makes every model book all four positions in every session, which gives $f=-0.39$, the most a memory can reveal. With the realistic log, three models rotate and deleting their memory leaks less, and no model shows a resolved cost of deletion. Remembered facts in sentences give no consistent sign: $f$ is 0.01 [$-0.16$, 0.21] with the request for confidentiality and 0.10 [$-0.08$, 0.32] without it.

\section{Closest Work}\label{app:closest}

\Cref{tab:related} compares this work with the closest work on removing data, as discussed in \cref{sec:related}.

\begin{table}[!htb]
\caption{The closest work on removing data. Earlier work measures what remains after removal, and this work measures what the agent's next actions reveal to a service that links them.}
\label{tab:related}
\centering
\small
\setlength{\tabcolsep}{3pt}
\begin{tabular}{@{}>{\raggedright\arraybackslash}p{4.2cm}>{\raggedright\arraybackslash}p{3.7cm}>{\raggedright\arraybackslash}p{3.6cm}>{\raggedright\arraybackslash}p{3.7cm}@{}}
\toprule
Work & Removed & Who learns & What is measured \\
\midrule
Exact deletion \cite{ginart2019forget,garg2020deletion} & the user's data & whoever inspects the system & what remains \\
Onion effect \cite{carlini2022onion} & exposed training examples & a membership attacker & exposure of the rest \\
Deletion and reconstruction \cite{cohen26} & some records & an observer of the outputs & reconstruction of the rest \\
After-deletion audits \cite{delbench} & an agent's memory & the user or an auditor & what persists \\
Secure forgetting \cite{ye2026secure} & an agent's memory & an observer of the agent & whether it acts as if it never saw the data \\
This work & an agent's memory, or all but a seed & the service that links choices & what the next actions reveal \\
\bottomrule
\end{tabular}
\end{table}

\section{Proofs}\label{app:proofs}

All sets are finite and logarithms are in base two. For a policy $M$ we write $\bar M=\sum_s\pi_sM_s$ for the distribution of the linked transcript, so that $I_M(S;Y)=\sum_s\pi_s\,\mathrm{KL}(M_s\,\|\,\bar M)$. We give each proof for direct observation, $Y=X$. A fixed channel applied to each action maps couplings of the actions to couplings of what the service sees, and every step below then applies to the distributions of the observed transcript. Lean~4 also checks every statement below except the following steps, which are paper proofs here: the direction from non-additivity to a positive price in \cref{thm:first} and the existence of the two-session perturbation; the random-tape form of \cref{thm:seed}, of which Lean checks the form with transcripts drawn in advance; \cref{cor:seed}; that leakage is at least that of one session; the chain rule for a revealed seed; the test that attains the total variation distance; the realisation of an agent from independent draws in \cref{thm:copy}; the counterexample without nesting; the moments of the beta distributions in the prediction of repeated deletion; and the comparison without re-readable inputs. The artifact gives the Lean name of each result. \Cref{thm:audit,thm:classes}, on hidden references, are stated here with their proofs.

\paragraph{Proof of \cref{thm:first}.}
Let $M$ be a coupling with the prescribed per-action distributions and write
\[
\log\frac{M_s}{\bar M}=\log\frac{M_s}{F_s}-\log\frac{\bar M}{\bar F}+\log F_s-\log\bar F .
\]
The term $\log F_s(x)=\sum_t\log p_{st}(x_t)$ is a sum of single-session terms, and $M_s$ has the same per-action distributions as $F_s$, so $\E_{M_s}\log F_s=\E_{F_s}\log F_s$. Taking expectations under $M_s$ and averaging over the prior gives
\begin{equation}\label{eq:decomp}
I_F-I_M=\sum_s\pi_s\bigl(\E_{M_s}g-\E_{F_s}g\bigr)-J(M),\qquad
J(M)=\sum_s\pi_s\,\mathrm{KL}(M_s\,\|\,F_s)-\mathrm{KL}(\bar M\,\|\,\bar F)\ge0 .
\end{equation}
$J$ is nonnegative because the divergence between the two joint distributions of the profile and the transcript is at least the divergence between their transcript marginals.

If $g$ is additive on the support of every $F_s$, then, since the support of $M_s$ lies in that of $F_s$, $\E_{M_s}g=\E_{F_s}g$. Then $I_F-I_M=-J(M)\le0$ for every coupling, and $P^\star=0$.

For the converse we use perturbations. Call $H=(H_s)_s$ a perturbation if each $H_s$ is bounded and $\E_{F_s}[H_s\mid X_t]=0$ for every session $t$. For small $u\ge0$, $M^u_s=F_s(1+uH_s)$ is then a coupling with the prescribed per-action distributions, and \eqref{eq:decomp} gives $I_F-I_{M^u}=u\,V(H)-J(M^u)$ with $V(H)=\sum_s\pi_s\E_{F_s}[H_sg]$. Since $J(M^u)\le\sum_s\pi_s\mathrm{KL}(M^u_s\|F_s)=O(u^2)$, a positive $V(H)$ makes $I_{M^u}<I_F$ for small $u$, and $P^\star>0$. Conversely, suppose $I_M<I_F$ for some coupling $M$, and set $H_s=M_s/F_s-1$ on the support of $F_s$. This is a perturbation, and $M^u=(1-u)F+uM$ for $u\in[0,1]$. Mutual information is convex in the channel from $S$ to $Y$ when the prior is fixed, so $u\mapsto I_{M^u}$ is convex. Its derivative at $u=0$ is $-V(H)$, because $J(M^u)=O(u^2)$. Convexity then gives $I_M\ge I_F-V(H)$, so $V(H)\ge I_F-I_M>0$.

\emph{Two sessions and one bit.} Suppose that for some profile $s$ and two sessions $i\ne j$ the average $\bar g(x_i,x_j)=\E_{F_s}[g\mid X_i=x_i,X_j=x_j]$ is not a function of $x_i$ plus a function of $x_j$. This is what it means for the service to gain from reading the two sessions together. Some rectangle then has $c=\bar g(a,b)-\bar g(a,b')-\bar g(a',b)+\bar g(a',b')\neq0$. Take the centred contrasts $f=\mathbb 1_a/p_{si}(a)-\mathbb 1_{a'}/p_{si}(a')$ and $h=\operatorname{sign}(c)\bigl(\mathbb 1_b/p_{sj}(b)-\mathbb 1_{b'}/p_{sj}(b')\bigr)$, and put $H_s(x)=f(x_i)h(x_j)$ and $H_{s'}=0$ for every other profile. This perturbation keeps every per-action distribution and has $V(H)=\pi_s|c|>0$. One stored bit realises it. After session $i$ the system stores $B=1$ with probability $(1+\varepsilon f(X_i))/2$, which equals $1/2$ given the profile because $f$ is centred. In session $j$ it draws its action from $p_{sj}(1+u\,h)$ if $B=1$ and from $p_{sj}(1-u\,h)$ if $B=0$. Averaging over $B$ gives the joint distribution $F_s\bigl(1+\varepsilon u\,f(x_i)h(x_j)\bigr)$.

\emph{Non-additivity gives a positive price.} If $g$ is not a sum of single-session terms on the support of some $F_s$, then some rectangle in two sessions $i,j$ fails while the other actions are held at a value $z$. The perturbation $f(x_i)h(x_j)\mathbb 1[x_{-ij}=z]$, with $f$ and $h$ built from that rectangle as above, keeps every per-action distribution and has positive value. Hence $P^\star>0$ exactly when $g$ is not additive on the support of some $F_s$, which proves \cref{thm:first}.

\paragraph{Proof of \cref{thm:seed}.}
Let the seed $R$ be the policy's random tape, the coins it would use in every session, drawn once. In session $t$ the system obtains the inputs of sessions 1 to $t$ and replays the policy on them with the coins in $R$, which rebuilds its state, and takes the policy's action. The distribution of $R$ does not depend on $S$, and every input and coin is the same as in the original policy, so the transcript has the same distribution. A channel acts afterwards and changes nothing.

\paragraph{Proof of \cref{cor:seed}.}
Seed-retaining deletion removes everything that depends on the user's data or actions and keeps $R$. The policy of \cref{thm:seed} stores nothing else, so after such a deletion it obtains its inputs again, replays the policy with the coins in $R$ and keeps the transcript distribution, whenever the deletion happens. With $M$ a coupling that attains the minimum, it leaks the minimum. Exact deletion before every session yields $F$, which leaks $I_F=\min_MI_M+P^\star$.

\paragraph{The state that protection needs.}
When sessions repeat the same task, $p_{st}=p_s$ for every $t$. Leakage is at least $I(S;Y_1)$, because $Y_1$ is part of $Y$ and its distribution is fixed. Call two actions $x,x'$ equivalent if they leave the same posterior over profiles, that is, $p_s(x)=c(x,x')\,p_s(x')$ for every $s$, and let $V(x)$ be the class of $x$. The policy that draws $X_1\sim p_s$, stores $V(X_1)$ and draws each later action from $p_s$ restricted to that class keeps every per-action distribution. Given $X_1$, a later action $x$ has probability $c(x,X_1)/\sum_{x'\in V(X_1)}c(x',X_1)$, which does not depend on the profile. The service can therefore simulate the later actions from $X_1$ alone, and the transcript is worth exactly one session to it in every decision.

That policy keeps the class of the first action. Suppose the second session depends on the first only through a state $Z$ with $M$ values, and let $V_1,V_2$ be any functions of the two actions. Given $Z=z$, the second session matches the value $v$ with some probability $q(v\mid z)$, independently of $V_1$. Hence
\[
\PP(V_1=V_2\mid s)=\sum_z\sum_v\PP(V_1=v,Z=z\mid s)\,q(v\mid z)\le\sum_z\PP(V_1=v_z,Z=z\mid s)\le\PP(V_1\in W\mid s),
\]
where $v_z$ maximises $\PP(V_1=v,Z=z\mid s)$ and $W=\{v_z\}$ has at most $M$ elements. With $V_1$ uniform on $k$ values the agreement is at most $M/k$. With $d$ independent users sharing one register, keeping every user's class means agreeing with probability one on a vector of classes that takes $k^d$ values with positive probability, which needs $M\ge k^d$.

\paragraph{Proof of \cref{prop:keyed}.}
With $p_{st}=p_s$ uniform on $C_s$, every coupling leaks at least $I(S;Y_1)$, as above, and repeating the first action attains it. For a random function $h_K$, the candidate with the smallest value is uniform on $C_s$, so the keyed choice keeps every per-action distribution; the candidate set and the key are the same in every session, so the keyed choice repeats its first action and leaks $I(S;Y_1)$. The key is drawn independently of $S$, and the candidates arrive with each request, so the policy stores nothing about the user.

\paragraph{The seed must stay secret.}
If the service also sees $R$, the chain rule gives $I(S;Y,R)=I(S;Y)+I(S;R\mid Y)$, and $I(S;R\mid Y)\le H(R)$.

\paragraph{A costly exact deletion is visible.}
With direct observation, $I_M=H(\bar M)-\sum_s\pi_sH(M_s)$, and $H(F_s)-H(M_s)=\mathrm{KL}(M_s\|F_s)$ because $\log F_s$ is additive and the per-action distributions agree. Therefore
\[
I_F-I_M=H(\bar F)-H(\bar M)-\sum_s\pi_s\,\mathrm{KL}(M_s\,\|\,F_s)\le H(\bar F)-H(\bar M).
\]
If exact deletion leaks strictly more, then $H(\bar F)>H(\bar M)$, so $\bar F\neq\bar M$. A test that sees one linked transcript and must say whether the memory was deleted has advantage at most $\TV(\bar M,\bar F)$, and the test that answers ``deleted'' on the transcripts that are more likely under $\bar F$ attains it. Seed-retaining deletion keeps the transcript distribution of every profile, so no test, even one that knows the profile, detects it. The argument uses that $F_s$ has the per-action distributions of $M_s$, which holds for exact deletion before every session; \cref{sec:detect} tests a single deletion empirically.

\paragraph{Proof of \cref{thm:copy}.}
Fix a path, that is, the draws $Y_1,\dots,Y_T$ and every other random choice. We show by induction over sessions that every option used up to session $t$, with the memory kept or deleted, lies in $\{Y_1,\dots,Y_t\}$. In session $t$ the agent either takes $Y_t$ or repeats a choice of its current memory period. That choice was made in an earlier session and lies in $\{Y_1,\dots,Y_{t-1}\}$ by the induction hypothesis. The agent without memory takes $Y_t$ in every session, so it uses exactly $\{Y_1,\dots,Y_T\}$. The set revealed with memory, kept or deleted, is therefore contained in the set revealed without memory on every path. Any measure that grows with the set of options revealed then gives $G\ge0$ and $E\le0$. That a given agent can be realised from independent draws in this way is an assumption about the agent.

\begin{proposition}[cost for a repeater]\label{prop:repeater}
If the agent repeats the first choice it makes after each deletion, the cost of deleting after session $t$, in options revealed, is $\Delta=1-\sum_a p_{s,1}(a)\,p_{s,t+1}(a)$, the probability that two choices without memory differ.
\end{proposition}

\paragraph{Proof of \cref{prop:repeater}.}
With the memory kept, the agent repeats its first choice in every session and reveals one option. With the memory deleted after session $t$, it repeats its first choice of each period: the draw of session 1, with distribution $p_{s,1}$, and the draw of session $t+1$, with distribution $p_{s,t+1}$, independent of the first. It reveals two options exactly when these differ, so $\Delta=\PP(Y_1\ne Y_{t+1})=1-\sum_ap_{s,1}(a)\,p_{s,t+1}(a)$.

\paragraph{Proof of \cref{prop:redraw}.}
The expected number of options revealed is $\sum_a\PP(a\text{ is revealed})$. If the regime is drawn once and kept, the periods are independent given the regime, and option $a$ is missing from all $n$ periods with probability $\sum_rl_r\,m_r(a)^n$. If it is drawn again at each deletion, each period misses $a$ with probability $\bar m(a)=\sum_rl_r\,m_r(a)$, independently, and $a$ is missing from all of them with probability $\bar m(a)^n$. Since $x\mapsto x^n$ is convex on $[0,1]$, $\sum_rl_r\,m_r(a)^n\ge\bar m(a)^n$ for every option, which proves the order. With one deletion, $n=2$, the difference for option $a$ is $\sum_rl_r\,m_r(a)^2-\bar m(a)^2=\mathrm{Var}_l(m_R(a))$.

The order of \cref{prop:redraw} extends to other measures when the regimes are nested.

\begin{proposition}[nested regimes]\label{prop:nested}
Suppose that in each period rotating reveals the options that copying would reveal plus a further set, and that the set of rotating periods is drawn independently of what the periods reveal, each period rotating with probability $q$. Among all such dependences between periods, keeping the regime gives the least expected value of every submodular measure of the revealed set, so drawing it again reveals at least as much. If the further set is the same in every period of a user, the same holds for every monotone measure.
\end{proposition}

The proof follows the chord inequality for submodular functions \cite{feige2011nonmonotone}.

\paragraph{Proof of \cref{prop:nested}.}
Call a measure $f$ of the revealed set submodular if adding a set to a larger set adds no more than adding it to a smaller one: $f(Y\cup Z)-f(Y)\le f(X\cup Z)-f(X)$ whenever $X\subseteq Y$. The number of distinct options, any increasing concave function of it and any weighted coverage are submodular. In period $e$, copying reveals a set $C_e$ and rotating reveals $C_e\cup R_e$, where $R_e$ is the further set of that period. If $Q$ is the set of periods that rotate, the service sees $U(Q)=\bigcup_eC_e\cup\bigcup_{e\in Q}R_e$. Fix the sets $(C_e,R_e)$ and let $\varphi(Q)=f(U(Q))$. For $Q'\subseteq Q$ and a period $e\notin Q$, $U(Q')\subseteq U(Q)$, so submodularity of $f$ gives $\varphi(Q\cup\{e\})-\varphi(Q)\le\varphi(Q'\cup\{e\})-\varphi(Q')$. The chord inequality of \citet[Lemma~2.2]{feige2011nonmonotone} then applies: if every period lies in the random set $Q$ with the same probability $q$, under any joint distribution, then $\E\varphi(Q)\ge(1-q)\varphi(\emptyset)+q\,\varphi(\text{all periods})$. Keeping the regime puts mass $1-q$ on no period rotating and $q$ on all of them, so it attains the right-hand side. Every other distribution, in particular an independent draw at each deletion, gives at least as much. Averaging over the sets $(C_e,R_e)$, which are independent of $Q$, proves the claim. If the further set is the same set $R$ in every period of a user, the service sees $B=\bigcup_eC_e$ when no period rotates and $B\cup R$ otherwise. For any monotone $f$, $\E f=f(B)+\PP(Q\ne\emptyset)\bigl(f(B\cup R)-f(B)\bigr)\ge(1-q)f(B)+q\,f(B\cup R)$, because $\PP(Q\ne\emptyset)\ge q$, and keeping the regime again attains the bound.

The certain bits are not submodular for every prior. When each option is acceptable independently of the others, with probability $\pi_a$, they are $\sum_{a\in U}-\log\pi_a$, a sum over the options seen, and the proposition covers them.

For monotone measures that are not submodular, the condition on the further set cannot be dropped. Take the probability that the service sees all four of $a,b,c,d$ over two periods. With nested regimes, $C_e=\emptyset$, $R_e$ equal to $\{a,b\}$ or $\{c,d\}$ with probability $1/2$ in each period and $q=1/2$, this probability is $1/4$ when the regime is kept and $1/8$ when it is drawn again. Without nesting the same measure fails as well: if one regime reveals $\{a,b\}$ or $\{c,d\}$ and the other $\{a,c\}$ or $\{b,d\}$, each with probability $1/2$ and with weight $1/2$ each, the probability is $1/2$ when the regime is kept and $1/4$ when it is drawn again, while the expected number of options is three in both cases, as \cref{prop:redraw} requires.

\paragraph{Two results for hidden references.}
With hidden references, a trusted tool shows the agent positions instead of names and maps them to the user's labels through a one-to-one map that is drawn uniformly and kept hidden. Let $h_d$ be the information in a uniform subset of size $d$ of the acceptable set.

\begin{theorem}[exact measure]\label{thm:audit}
If positions and public context are independent of the profile, then for any policy, memory and model what the service sees is equivalent to a uniform subset of the acceptable set whose size $D$, the number of distinct options used, is independent of the profile. Leakage is $\E\,h_D$, with $h_d$ the information in a uniform subset of size $d$, and a policy whose $D$ is stochastically larger gives the service at least as much in every decision.
\end{theorem}

The last claim follows from Blackwell's comparison of experiments \cite{blackwell53,torgersen1991comparison}. What decides $D$ is how often the agent declines to repeat.

\begin{theorem}[classes]\label{thm:classes}
On every path, $\max\{\tau,1+N\}\le D\le\min\{\nu,1+N+\beta\}$, where $N$ counts the sessions in which the agent picks a new option although one it used before is available, $\beta$ the most options a menu hides, $\tau$ the fewest options that meet every menu and $\nu$ the number of acceptable options.
\end{theorem}

An agent that never declines a repeat thus reveals at most $\beta+1$ options, whatever its memory. When menus are complete the bounds coincide and $D=1+N$; with stock-outs they separate.

\paragraph{Proof of \cref{thm:audit}.}
Replace each label in the receipts by its rank in order of first appearance. This pattern, together with the public context, has a distribution that does not depend on the secret, because the agent's whole execution is independent of the profile and of the hidden injection $J$. Given an execution that uses $d$ distinct positions, $J$ is a uniform injection into the acceptable set, so their labels, in order of first appearance, are a uniform sample without replacement from that set. The unordered set therefore carries everything informative: from the set alone one can draw the pattern and the context given its size and assign the labels to first appearances in uniform order, which reproduces the receipts. Conditioning on $D$, which is independent of the profile, gives leakage $\E h_D$. If one policy has $\PP(D\ge d)$ at least as large as another at every $d$, couple the two counts by a common quantile so that $D_+\ge D_-$. Given a set of size $D_+$, a uniform subset of size $D_-$ is a uniform subset of the acceptable set of that size. The service of the first policy can thus simulate what the second reveals, and by Blackwell's theorem it does at least as well in every decision \cite{blackwell53}. A single receipt is a uniform label from the acceptable set under every policy, so no statistic of one session tells policies apart.

\paragraph{Proof of \cref{thm:classes}.}
Assume every choice is acceptable and lies in the session's menu $B_t$, and let $U_{t-1}$ be the set of options used before session $t$. A choice is new when it is not in $U_{t-1}$. A new choice is either a declined repeat, if some used option was available, $B_t\cap U_{t-1}\ne\emptyset$, or forced, if none was. A forced novelty needs $U_{t-1}\cap B_t=\emptyset$, so $|U_{t-1}|\le\beta$. Each novelty increases $|U|$ by one, so forced novelties occur at distinct sizes of $U_{t-1}$ in $\{0,\dots,\beta\}$, and there are between one, the first session, and $\beta+1$ of them. Hence $1+N\le D\le1+N+\beta$. The options used meet every menu, so $D\ge\tau$, and $D\le\nu$ because every choice is acceptable.

\paragraph{When the candidates change.}
A seed alone then does strictly worse than a memory. Let two sessions each offer $m\ge2$ of $m+1$ acceptable options, each menu omitting a different option chosen at random, and let each action be uniform on its menu. If past inputs cannot be obtained again, the second session sees only its own menu and the seed. A rule that must work on every pair of such menus changes option, on some pair, with probability at least $2/(m+1)$ \citep[Thm.~3.5]{bavarian20}, and consistent sampling attains this on every pair. A memory that holds the first menu and choice changes only when the first choice is missing from the second menu, with probability $1/m$, the least that any coupling of the two uniform distributions allows. Each change reveals a second option, so in the worst case over menus the seed alone reveals strictly more options.

\end{document}